\documentclass[11pt]{article}
\ifdefined\XeTeXversion\else\pdfoutput=1\fi
\usepackage[utf8]{inputenc}
\usepackage[T1]{fontenc}
\usepackage{lmodern}
\usepackage{microtype}
\usepackage{amsmath,amssymb,amsthm}
\usepackage{booktabs}
\usepackage{graphicx}
\usepackage[table]{xcolor}
\definecolor{ours}{RGB}{229,237,245}
\usepackage[round]{natbib}
\usepackage[margin=1.05in]{geometry}
\usepackage[colorlinks=true,linkcolor=blue,citecolor=blue,urlcolor=blue]{hyperref}
\usepackage{url}
\usepackage{placeins}

\newtheorem{definition}{Definition}
\newtheorem{problem}{Problem}


\title{Turning Aerial LiDAR Surveys into Digital Twins\\ for Model Training with Racine-Lidar-F}
\author{Racine AI Team\\ Paul Lemaistre, Andr\'e-Louis Rochet\\ Racine.ai\\ \texttt{contact@racine.ai}}
\date{}

\begin{document}
\maketitle

\begin{abstract}
Building a training scene for perception and control models from an aerial LiDAR survey requires a class for each point. We present Racine-Lidar-F, an ensemble of a point transformer and a sparse convolutional network trained on the public FRACTAL benchmark. It assigns seven classes with the codes of the French Lidar HD survey, so a twin builder that reads the survey can read its output. On the 966 million labelled points of the official test split, it reaches a mean intersection over union of 84.68 and labels 97.11\% of the points correctly, above every value we found published by other authors on this split. One network with one view reaches 83.60, and the public baseline of the mapping agency reaches 77.51 in the same program with the same correction. Averaged with a public Point Transformer V3, it reaches 85.45, and no class scores lower than with our model alone. We then build the surfaces of a twin from the predicted labels and from the reference labels of every test patch. The ground lies 1.1~cm from its reference on average, the roofs 0.7~cm, and 94.9\% of the building footprint coincides.
\end{abstract}

\section{Introduction}\label{sec:intro}

Models that perceive and act in the physical world are increasingly trained in simulation, and a simulator needs places. Hand-built scenes are expensive and few. A national aerial LiDAR survey covers a whole country at tens of points per square metre, so it is a natural source of real places at real scale. A raw point cloud is not yet a scene, however. A simulator must know which points form the ground a vehicle rolls on, which belong to a roof, which are foliage that a rotor must avoid, and which are water. Semantic segmentation supplies this information, and its errors propagate to everything built on top of it.

\begin{figure}[t]
\centering
\includegraphics[width=\linewidth]{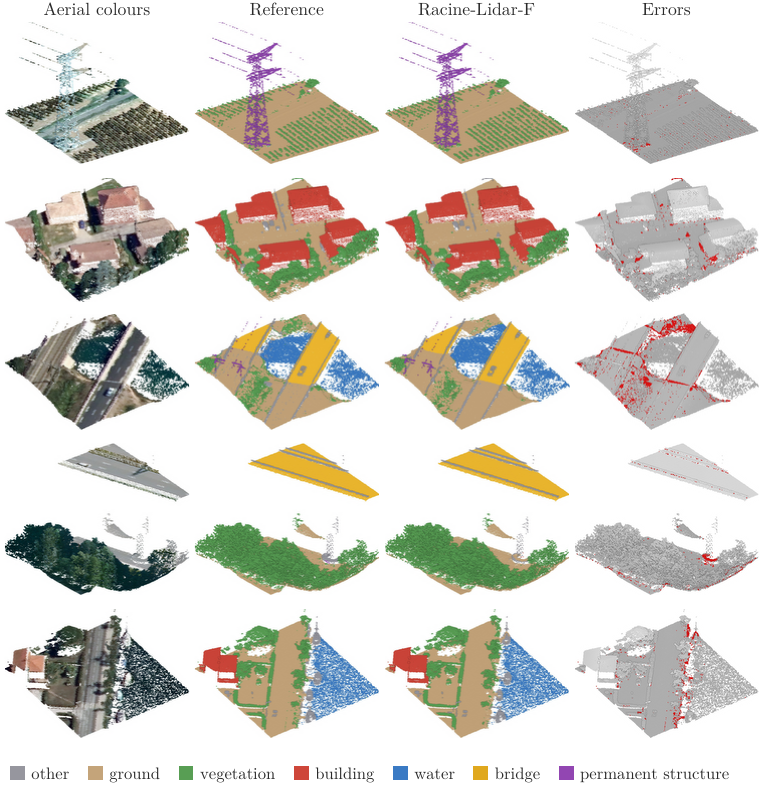}
\caption{Five patches of the test split, chosen on their reference labels for the variety of their classes. A pylon in a vineyard, a village, a river crossing, a deck above a wooded valley and a riverside road. The last column shows in red the points whose predicted class differs from the reference.}
\label{fig:examples}
\end{figure}

This paper describes Racine-Lidar-F, a semantic segmentation model for aerial LiDAR, and measures what its labels are worth for the construction of digital twins. The model combines a point transformer of the LitePT family \citep{yue2026litept} and a sparse residual U-Net \citep{choy2019minkowski,graham2018submanifold}, both trained on FRACTAL \citep{gaydon2024fractal}, a public benchmark of 100,000 patches extracted from the French Lidar HD survey. It assigns each point one of seven classes and writes them with the codes of the survey itself, so a twin builder that reads the survey can read the output of the model. The three vegetation codes of the survey are merged into one. Figure~\ref{fig:examples} shows five places labelled in this way.

Three contributions organize the paper. First, we report the model and its scores on the official FRACTAL test split, and we place them next to the best results of other authors that we found published on that split. Second, we run two public models in the same program, the baseline of the national mapping agency and a Point Transformer V3, and we fit the same final correction of the class priors to every model on the validation split. Third, we follow the labels into the construction of a digital twin. We measure what each class receives by mistake and what it loses, and we compare the surfaces built from predicted labels with those built from reference labels on 10,000 places.

\section{Related work}\label{sec:related}

DALES \citep{varney2020dales} covers ten square kilometres with eight classes, and ECLAIR \citep{melekhov2024eclair} and Turin3D \citep{barco2025turin3d} add utility corridors and a city centre. SensatUrban \citep{hu2021sensaturban} covers cities by photogrammetry. FRACTAL \citep{gaydon2024fractal} covers 250~km$^2$. It samples rare classes and difficult terrain on purpose, from an area of 17,440~km$^2$ in five French regions, and its labels were corrected by hand before delivery. PureForest \citep{gaydon2024pureforest} uses the same survey for tree species.

PointNet and PointNet++ \citep{qi2017pointnet,qi2017pointnetpp} process points directly. RandLA-Net \citep{hu2020randla} makes this tractable for large scenes by random sampling and is the architecture of the public FRACTAL baseline. KPConv \citep{thomas2019kpconv} defines convolutions on points, while sparse voxel networks \citep{graham2018submanifold,choy2019minkowski} run ordinary convolutions on occupied voxels only. Superpoint Transformer \citep{robert2023spt} reasons on groups of points. Point Transformer V3 \citep{wu2024ptv3} serializes the cloud and applies attention in windows, and LitePT \citep{yue2026litept} keeps convolutions in the early stages and attention in the deep ones, with fewer parameters.

The mapping agency publishes a RandLA-Net with a mean intersection over union (mIoU) near 77.5 \citep{ign2024baseline}. \citet{salvatierra2026spatially} retrain three networks under one pipeline and obtain 84.05 with Point Transformer V3, 79.78 with KPConv and 70.56 with RandLA-Net. \citet{singh2026evaluation} adapts the frozen Utonia encoder \citep{zhang2026utonia} with 3.6\% of the training area and reaches 80.7. A Point Transformer V3 trained on positions and intensity reports 84.6 on its model card \citep{longshanks2026ptv3}. \citet{salvatierra2026spatially} also argue that mIoU hides the spatial severity of errors, and propose distances between a wrong point and the nearest point of its predicted class. Our scene and twin errors share that motivation, and they are read in the units of a scene.

City3D \citep{huang2022city3d} and Building3D \citep{wang2023building3d} reconstruct buildings from aerial points that are already labelled. CARLA \citep{dosovitskiy2017carla}, AirSim \citep{shah2017airsim} and Isaac Gym \citep{makoviychuk2021isaacgym} train and test agents in scenes that are mostly authored by hand, and UrbanScene3D \citep{lin2022urbanscene3d} offers scanned cities to aerial robots. Randomization of appearance helps transfer to the real world \citep{tobin2017domain}. The step between the survey and the simulator, where each point receives its class, is the subject of this paper.

\section{Problem statement}\label{sec:problem}

\begin{figure}[t]
\centering
\includegraphics[width=\linewidth]{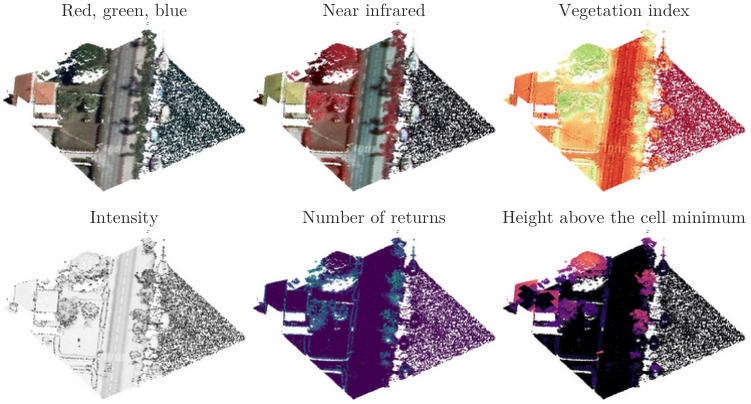}
\caption{One patch of the test split seen through six views of its input features. The near-infrared view replaces red, green and blue by near infrared, red and green, so that living plants appear red. The river on the right returns few points.}
\label{fig:inputs}
\end{figure}

\begin{figure}[t]
\centering
\includegraphics[width=.78\linewidth]{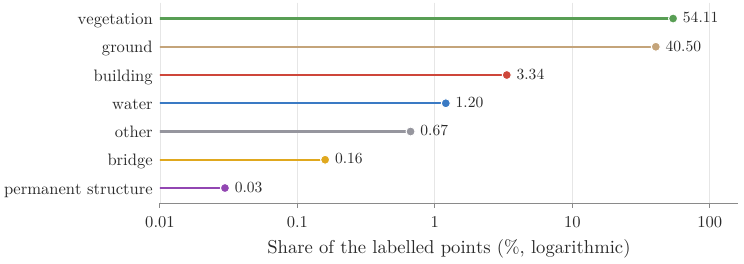}
\caption{Share of each class among the 966 million labelled points of the test split. Ground and vegetation hold 95\% of the points. Permanent structures hold 0.03\% and have the same weight as each of them in the mean score.}
\label{fig:frequency}
\end{figure}

A patch is a set of $N$ points with coordinates in metres, colour and near infrared taken from aerial imagery, return intensity, return number and number of returns. The reference label $y_i$ of point $i$ belongs to seven classes: ground, vegetation, building, water, bridge, permanent structure and other. Points flagged as artefacts carry no label and are left out of every score. Figure~\ref{fig:inputs} shows what the survey records on one patch, and Figure~\ref{fig:frequency} shows how unevenly the classes share the points.

\begin{problem}\label{prob:main}
Given a patch, predict $\hat y_i$ for every labelled point so that a scene built from $\hat y$ is as close as possible to the scene built from $y$.
\end{problem}

The usual score is the mean over classes of the intersection over union, computed on the confusion matrix of the whole test split, together with the overall accuracy (OA), which is the share of points correctly labelled. Both are reported in percent. They do not say what an error does to a scene, so we add two measures.

\begin{definition}[Scene errors]\label{def:scene}
For a class $c$, the intrusion is the share of the points labelled $c$ by the model whose reference label is another class. The omission is the share of the points of reference class $c$ that the model labels otherwise.
\end{definition}

Intrusion adds matter that the real place does not have, and omission removes matter that it has. The two act differently on training. A scene with omitted pylons gives a drone no example of them, whereas a scene with intruding pylons adds obstacles that do not exist.

\begin{definition}[Twin errors]\label{def:twin}
Divide a patch into cells of one square metre and say that a cell contains a class when at least three of its points carry it. For a labelling $\ell$, let $g_\ell$ be the mean height of the ground points of a cell and $t^c_\ell$ the maximum height of the points of class $c$. The ground error is the mean of $|g_{\hat y}-g_y|$ over the cells that contain ground under both labellings. The roof error is the mean of $|t^{\mathrm{building}}_{\hat y}-t^{\mathrm{building}}_y|$ over the cells that contain building under both, and the canopy error is defined in the same way on vegetation. The footprint score of class $c$ is the intersection over union of the two sets of cells that contain it.
\end{definition}

The twin errors compare two readings of the same points. They isolate the effect of the labels from the accuracy of the sensor and from the choices of a mesh builder.

\section{Model and training}\label{sec:model}

\subsection{Inputs and networks}
\label{sec:inputs}

Each point enters the networks through 16 channels: its centred coordinates (3), ten features, and a constant upward normal $(0,0,1)$ (3). The features are red, green, blue and near infrared in $[0,1]$, a vegetation index and a water index in $[-1,1]$, the logarithm of the intensity over that of its 99th percentile in the patch, clipped to $[0,1]$, the ratio of return number to number of returns, the number of returns divided by 5 and clipped to $[0,1]$, and the height above the lowest point of the surrounding cell of 2~m, divided by 100 and clipped to $[0,2]$.

Heights are measured from the lowest point of a patch. In a few patches this point is a stray return, up to 670~m below the terrain, and the whole place then seems to float. We sort the heights and look for a gap of at least 10~m with at most 3\% of the points under it. The points under the gap are left out of the inputs and receive the class other. The rule reads heights only and uses no label. It changes 39 of the 10,000 validation patches and 41 of the test patches, and none of the points that it removes carries a label on the validation split.

\begin{figure}[t]
\centering
\includegraphics[width=\linewidth]{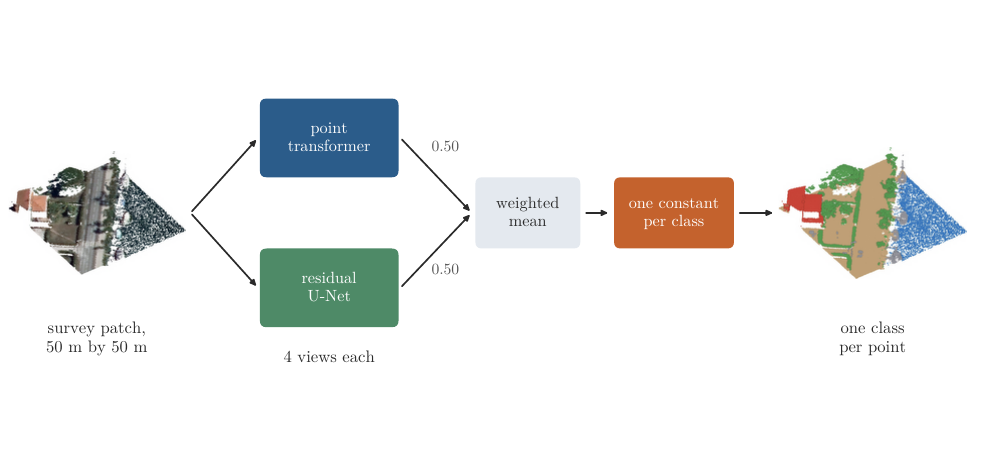}
\caption{From a survey patch to one class per point. Each network sees four views of the patch, the probabilities are averaged with the weights written on the arrows, and one constant per class is applied before the maximum is taken.}
\label{fig:pipeline}
\end{figure}

\begin{figure}[t]
\centering
\includegraphics[width=\linewidth]{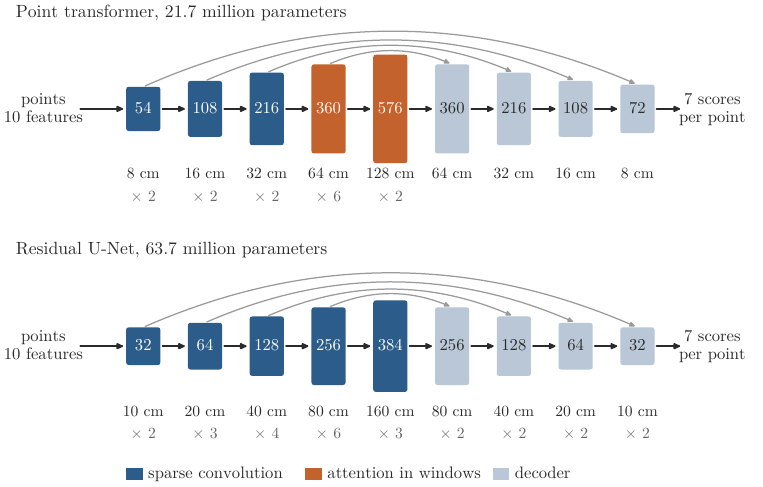}
\caption{The two architectures of the ensemble. The number in a block is its count of channels, the length under it is the side of its voxels, and the last line is the number of layers of the stage. The transformer convolves in the three fine stages and applies attention in the two coarse ones. The residual U-Net convolves at every stage. Each point enters both networks through 16 channels.}
\label{fig:network}
\end{figure}

The ensemble has two members (Figure~\ref{fig:pipeline}). The first is a point transformer that follows LitePT with our own widths. It has five encoder stages of 54 to 576 channels, voxels of 8~cm and 21.7~million parameters, between the small and the base models of \citet{yue2026litept}, which have 12.7 and 45.1~million. The second is a residual U-Net on sparse voxels of 10~cm with the block counts of ResNet-34 \citep{he2015resnet} and 63.7~million parameters. Figure~\ref{fig:network} shows the two architectures. In each network the features of a voxel are copied back to its points and joined with the ten features and the normal of the point. A head of two linear layers then gives one score per class to every point, without interpolation from a reduced cloud.

\subsection{Training and inference}

Both networks are trained twice on the training split. The first training runs for up to seven epochs on two cards of the Leonardo supercomputer, with four patches per card and at most 110,000 points per patch. We keep the seventh epoch of the transformer and the fourth of the U-Net, which was the best on the validation split. The base learning rate is $4\cdot10^{-4}$ for the transformer and $1.5\cdot10^{-3}$ for the U-Net, with a weight decay of 0.02 and a moving average of decay 0.998. The loss adds a weighted cross-entropy, with a label smoothing of 0.05, and a Lov\'asz-Softmax term \citep{berman2018lovasz} of weight 1.2. Class weights follow the inverse frequency to the power 0.3 and stay between 0.6 and 4. Patches that hold rare classes are drawn more often in each epoch. Those with at least 50 points of bridge or of permanent structure are repeated 5 and 10 times for the transformer, 4 and 8 times for the U-Net, and those with at least 200 points of water are repeated twice. This first training read richer inputs than Section~\ref{sec:inputs}, with surface normals estimated from 16 neighbours and heights above the 5th percentile of a cell.

The second training is short and runs on one workstation card. It starts from the weights of the first and adapts them to the inputs of Section~\ref{sec:inputs}, which need no search of neighbours. It draws 38,460 patches for the transformer and 52,540 for the U-Net, with replacement and with more weight on the patches that hold a rare class. The learning rate rises over 300 steps to $1.5\cdot10^{-4}$ and $4\cdot10^{-4}$, then falls to zero along a cosine. Each patch is turned by a random angle, mirrored half of the time and scaled by up to 5\%. Its colours are varied by up to 15\% and the logarithm of its intensity by up to 5\%. The weights kept are a moving average of decay 0.999.

Class probabilities are averaged over the two members with weights 0.5 and 0.5, and over four views of each patch, made of the four quarter turns. The fast mode keeps the transformer and one view.

A weighted loss shifts the raw probabilities away from the class frequencies. The last step multiplies the probability of class $c$ by a constant $w_c$ and takes the maximum. This is the post-hoc form of logit adjustment \citep{menon2021logit}, with constants fitted on held-out data in the spirit of temperature scaling \citep{guo2017calibration}. It adds seven numbers to the model and changes no weight. Section~\ref{sec:protocol} describes how they are fitted, and Figure~\ref{fig:multipliers} gives their values.

\section{From labels to twins}\label{sec:twin}

\begin{figure}[t]
\centering
\includegraphics[width=\linewidth]{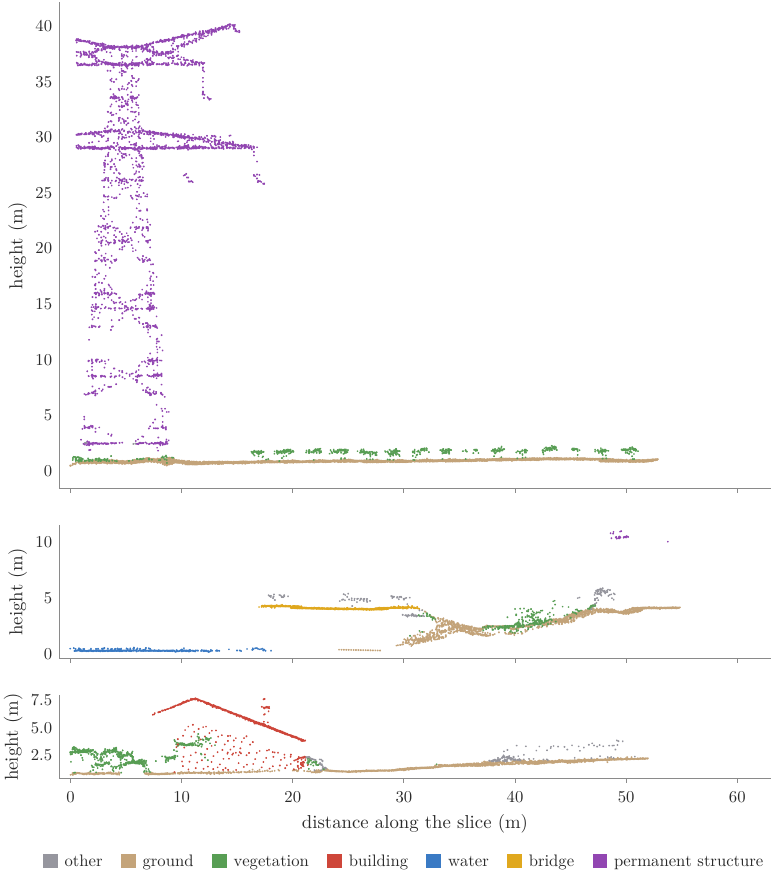}
\caption{Vertical slices of three patches of the test split, 2 to 5~m thick, coloured by the class that Racine-Lidar-F predicts. A pylon above a vineyard (top), a bridge over a river (middle) and a house with its hedge (bottom).}
\label{fig:slices}
\end{figure}

\begin{figure}[t]
\centering
\includegraphics[width=\linewidth]{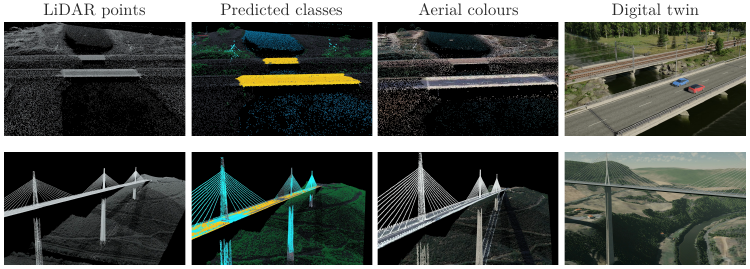}
\caption{Frames from the demonstration film released with the first version of the model \citep{racine2026lidarf}, for a road and rail crossing (top) and a cable-stayed viaduct (bottom). The columns show the raw points, the classes predicted by that version, the coloured points, and a rendered twin. The crossing is labelled by the transformer in one view and the viaduct by an ensemble of three networks. The pylons and stays of the viaduct have a neutral shade in the third column. The twins of the last column were built for the film from the survey products and the reference labels of the mapping agency, with procedural geometry. Figures~\ref{fig:layers} and~\ref{fig:surfaces} show layers and surfaces built from predicted classes. In the second column, yellow is bridge, cyan is permanent structure, green is vegetation, blue is water and red is building.}
\label{fig:film}
\end{figure}

\begin{figure}[t]
\centering
\includegraphics[width=\linewidth]{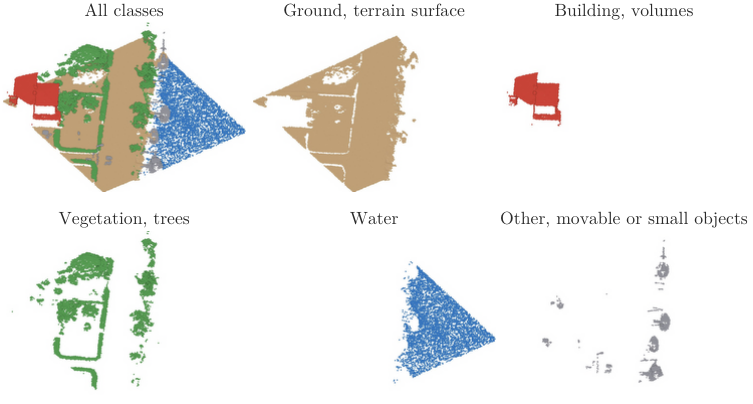}
\caption{The layers that a twin builder receives for one patch of the test split. All of them come from the classes predicted by Racine-Lidar-F.}
\label{fig:layers}
\end{figure}

A digital twin for training must give an agent the same constraints as the real place. Each class of the model supplies one of them. Ground points become the terrain surface, which sets where a vehicle can roll, land or walk. Building points become roofs and volumes, which set what must be avoided and what blocks the view of a camera. Vegetation points become trees with a position, a height and a crown. Water and bridge points separate two surfaces that share the same horizontal position, and a scene that confuses them places a road on a river. Permanent structures are the pylons, masts and cables that a drone must see. Figure~\ref{fig:slices} cuts three places vertically. The ground runs as one line under the vines, the deck stands above the water, and the roof closes the house. Figure~\ref{fig:layers} separates one patch into its predicted layers. Figure~\ref{fig:film} illustrates the intended path from a survey to a rendered twin on two places.

The labels use the codes of the survey, so the same builder accepts the survey's own classes where they exist and the output of the model elsewhere. This matters because the survey delivers its corrected classes some time after the raw points, and because surveys of other countries often separate fewer classes. A scene built in this way has the geometry of a real place, and appearance can then be varied over it, as domain randomization requires \citep{tobin2017domain}, before perception and control models are trained in it.

\begin{figure}[t]
\centering
\includegraphics[width=\linewidth]{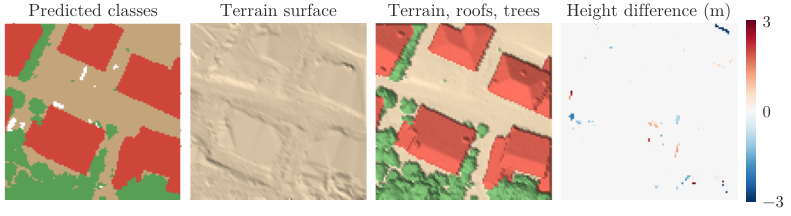}
\caption{From labels to surfaces on one village patch of the test split, 50~m wide. The predicted classes on a grid of 50~cm, the terrain interpolated through the ground points, the same terrain with roofs and tree crowns, and the difference with the surface built from the reference labels.}
\label{fig:surfaces}
\end{figure}

An error of the labels becomes an error of the scene. A hedge read as ground raises the terrain, a roof read as vegetation removes a building, and a bridge read as ground closes a passage. The scene errors of Definition~\ref{def:scene} count the points concerned, and the twin errors of Definition~\ref{def:twin} measure the surfaces that result. Figure~\ref{fig:surfaces} follows one village patch to its surfaces. The labels give a terrain, the roofs and the crowns on a grid of 50~cm. On 98.6\% of the cells, the height is within 10~cm of the height obtained from the reference labels.

\section{Evaluation protocol}\label{sec:protocol}

All scores use the 10,000 patches of the official test split, which hold 966,301,920 labelled points. The networks were trained on the training split. The input scaling, the weights of the members and the class constants were chosen on the validation split. The first training had been scored on the test split before, with the public release. The final model was then read twice on it. The first reading was made without the rule for stray returns of Section~\ref{sec:model} and gave an mIoU of 83.98 and an overall accuracy of 97.16\%. This mIoU was below both Point Transformer V3 of Table~\ref{tab:published}. The score on permanent structures was low, at 70.7, and we looked for the cause on the validation split. The five worst validation patches held 84\% of the points that the transformer wrongly gave to permanent structures, and all five contained stray returns. The rule was written on that split, the weights and the constants were chosen again by the same procedure, and the second reading gave the scores of this paper. The rule, the weights and the constants were set without the test labels. The rule is also applied to the replay of the Point Transformer V3, whose heights are measured in the same way.

Table~\ref{tab:published} quotes scores as their authors report them. They come from different pipelines, and the table is a survey of the literature. Table~\ref{tab:rerun} is a controlled comparison. The public RandLA-Net of the mapping agency \citep{ign2024baseline}, the public Point Transformer V3 with the best score of Table~\ref{tab:published} \citep{longshanks2026ptv3} and Racine-Lidar-F are run by one program on the same patches. The RandLA-Net keeps its own input chain, with a grid of 25~cm, at most 40,000 points and an interpolation of its scores to the full cloud from ten neighbours. The Point Transformer V3 has 46.2~million parameters and receives the positions and the intensity on a grid of 20~cm. We average four passes, and we chose its intensity scaling on validation patches.

We also report a second system, which averages the probabilities of Racine-Lidar-F with those of this public Point Transformer V3. Its share is chosen among 0.3, 0.5 and 0.7 on the validation split, by the procedure described below. This system is listed under its own name in every table, and its scores are never given as those of Racine-Lidar-F alone.

Each model receives class constants fitted by one procedure. We maximize the mIoU of the model on the 10,000 patches of the official validation split, which hold 918,578,445 labelled points. The search changes one constant at a time, over a range that starts between 1/16 and 8 and narrows at each of four passes. The weights of the two members are chosen among five candidates in the same way, by a fit on one half of the validation patches and a score on the other half. Two of the candidates also contain the networks of the first training, and would be kept only for a gain of 0.2 points. The constants are then frozen before each reading of the test split. We report every model with and without them.

Points of a patch are not independent, so intervals come from a bootstrap over patches with 1,000 resamples, and we give the 2.5 and 97.5 percentiles. Differences between models use the same resamples for both.

\section{Results}\label{sec:results}

\subsection{Scores against the literature}

\begin{figure}[t]
\centering
\includegraphics[width=\linewidth]{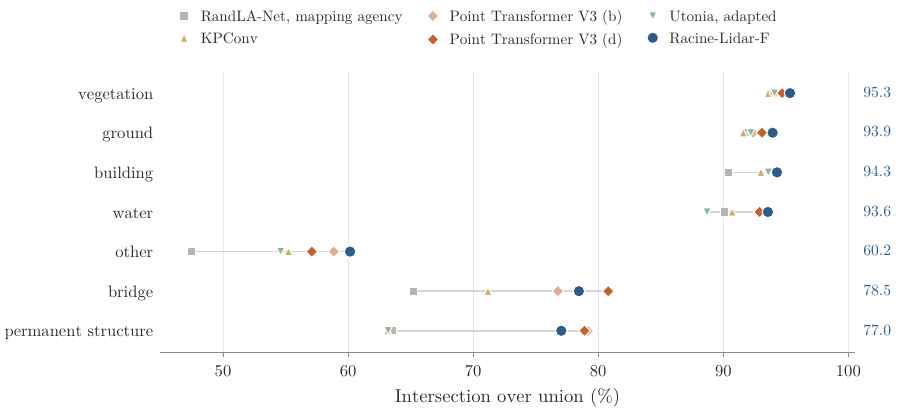}
\caption{Intersection over union per class for six of the models of Table~\ref{tab:published}, whose notes give the letters. The grey line joins the lowest and the highest score of a class, and the column on the right gives the values of Racine-Lidar-F.}
\label{fig:classes}
\end{figure}

Racine-Lidar-F reaches an mIoU of 84.68 and labels 97.11\% of the test points correctly, which are the two highest values of Table~\ref{tab:published} for a single system. The next ones are those of a public Point Transformer V3, at 84.6 and 96.7\%. The lead is 0.4 points in overall accuracy and about 0.1 point in mIoU. Racine-Lidar-F has the best score of the single systems on four classes, which are the ground, the vegetation, the water and the class other. A Point Transformer V3 is ahead on the three others, by 0.1 points on buildings and 2.3 on bridges for one ($d$), and by 2.2 on permanent structures for the other ($b$). Figure~\ref{fig:classes} shows the same scores class by class. The models agree within a few points on the four most frequent classes, and they separate on the three rare ones.

\begin{table}[t]
\centering
\footnotesize
\setlength{\tabcolsep}{3pt}
\begin{tabular}{lccccccccc}
\toprule
 & mIoU & OA & other & ground & veg. & build. & water & bridge & perm. \\
\midrule
RandLA-Net$^{a}$ & 77.5 & 96.1 & 47.5 & 91.9 & 93.8 & 90.4 & 90.1 & 65.2 & 63.5 \\
RandLA-Net$^{b}$ & 70.56 & 95.56 & 45.3 & 91.1 & 93.2 & 86.5 & 90.1 & 51.3 & 36.6 \\
KPConv$^{b}$ & 79.78 & 96.03 & 55.2 & 91.6 & 93.6 & 93.0 & 90.7 & 71.2 & 63.2 \\
Point Transformer V3$^{b}$ & 84.05 & 96.41 & 58.9 & 92.4 & 94.1 & 94.1 & 92.9 & 76.8 & \textbf{79.2} \\
Utonia, LoRA$^{c}$ & 80.7 & 96.3 & 54.6 & 92.2 & 94.1 & 93.6 & 88.7 & 78.5 & 63.2 \\
Point Transformer V3$^{d}$ & 84.6 & 96.7 & 57.1 & 93.1 & 94.7 & \textbf{94.4} & 92.9 & \textbf{80.8} & 78.9 \\
\rowcolor{ours} Racine-Lidar-F$^{e}$ & \textbf{84.68} & \textbf{97.11} & \textbf{60.2} & \textbf{93.9} & \textbf{95.3} & 94.3 & \textbf{93.6} & 78.5 & 77.0 \\
\midrule
Racine-Lidar-F and PTv3$^{d,e}$ & 85.45 & 97.14 & 60.8 & 94.0 & 95.4 & 94.6 & 93.6 & 80.0 & 79.9 \\
 
\bottomrule
\end{tabular}
\caption{Scores published on the 10,000 patches of the official FRACTAL test split, in percent, as reported by their authors. OA is the overall accuracy, and the seven right columns are intersections over union per class. Bold marks the best value of a column among the models above the last rule, and the shaded row is our model. The last row averages our model with the public Point Transformer V3$^{d}$. Pipelines, inputs and training budgets differ between rows. Sources: $^{a}$~model card of the mapping agency \citep{ign2024baseline}, $^{b}$~\citet{salvatierra2026spatially}, $^{c}$~\citet{singh2026evaluation}, trained on 3.6\% of the area, $^{d}$~model card of a public checkpoint \citep{longshanks2026ptv3}, $^{e}$~this paper, with the constants fitted on the validation split (Table~\ref{tab:rerun}).}
\label{tab:published}
\end{table}

\subsection{Comparison under one protocol}

Table~\ref{tab:rerun} gives the scores of the models run by one program and corrected in the same way. Racine-Lidar-F is 7.2 points of mIoU above the RandLA-Net of the mapping agency, with an interval of 5.8 to 8.5 and a better score on all seven classes. It is 0.6 points above the public Point Transformer V3, with an interval of $-0.4$ to 1.7, so their mIoU is close to a tie. Without constants, the two are level at 84.13 and 84.12. The overall accuracy of Racine-Lidar-F is 97.11\%, with an interval of 97.04 to 97.18, against 96.68\% and 96.59 to 96.76.

\begin{figure}[t]
\centering
\includegraphics[width=\linewidth]{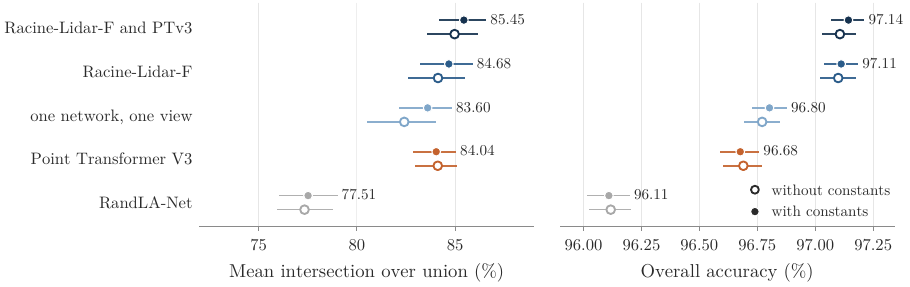}
\caption{Scores of the models of Table~\ref{tab:rerun} without and with the class constants. The lines are 95\% intervals over patches.}
\label{fig:models}
\end{figure}

Without constants, the replay of the RandLA-Net gives an mIoU of 77.33 and its authors report 77.5. The replay of the Point Transformer V3 gives 84.12 and its model card reports 84.6. The difference is mostly on water, with 89.8 against 92.9. The fast mode of Racine-Lidar-F, with one network and one view, reaches 83.60. Figure~\ref{fig:models} shows both scores with their intervals.

\begin{table}[t]
\centering
\footnotesize
\setlength{\tabcolsep}{3pt}
\begin{tabular}{lccccccccccc}
\toprule
 & const. & mIoU & OA & other & ground & veg. & build. & water & bridge & perm. \\
\midrule
RandLA-Net & no & 77.3 [76.0, 78.7] & 96.1 & 47.6 & 92.0 & 93.9 & 90.5 & 90.0 & 65.2 & 62.1 \\
Point Transformer V3 & no & 84.1 [83.0, 85.1] & 96.7 & 56.9 & 93.0 & 94.7 & 94.4 & 89.8 & \textbf{81.2} & \textbf{78.9} \\
One network, one view & no & 82.4 [80.6, 84.0] & 96.8 & 56.7 & 93.3 & 94.8 & 93.9 & 92.8 & 77.2 & 68.3 \\
\rowcolor{ours} Racine-Lidar-F & no & 84.1 [82.6, 85.5] & \textbf{97.1} & 59.9 & \textbf{93.9} & \textbf{95.3} & 94.2 & 93.1 & 79.1 & 73.4 \\
Racine-Lidar-F and PTv3 & no & \textbf{85.0} [83.6, 86.1] & \textbf{97.1} & \textbf{60.6} & \textbf{93.9} & \textbf{95.3} & \textbf{94.6} & \textbf{93.5} & 79.7 & 77.2 \\
\midrule
RandLA-Net & yes & 77.5 [76.1, 79.0] & 96.1 & 50.1 & 92.0 & 93.9 & 90.6 & 90.4 & 64.0 & 61.7 \\
Point Transformer V3 & yes & 84.0 [82.9, 85.0] & 96.7 & 56.6 & 93.0 & 94.7 & 94.4 & 89.8 & \textbf{81.4} & 78.4 \\
One network, one view & yes & 83.6 [82.2, 84.8] & 96.8 & 57.8 & 93.2 & 94.9 & 93.9 & 92.9 & 78.0 & 74.4 \\
\rowcolor{ours} Racine-Lidar-F & yes & 84.7 [83.3, 85.9] & \textbf{97.1} & 60.2 & 93.9 & 95.3 & 94.3 & \textbf{93.6} & 78.5 & 77.0 \\
Racine-Lidar-F and PTv3 & yes & \textbf{85.4} [84.2, 86.6] & \textbf{97.1} & \textbf{60.8} & \textbf{94.0} & \textbf{95.4} & \textbf{94.6} & \textbf{93.6} & 80.0 & \textbf{79.9} \\
 
\bottomrule
\end{tabular}
\caption{Controlled comparison on the 10,000 patches of the test split, in percent. All the models are run by one program. The second column says whether the class constants fitted on the validation split are applied. Brackets give the 95\% interval of the mIoU over patches. One network is the fast mode of Racine-Lidar-F, with the point transformer and one view. The last row of each half averages Racine-Lidar-F with the public Point Transformer V3 (PTv3). Bold marks the best value of a column within each half, and the shaded rows are our model. Values are rounded to one decimal, so that 85.45 appears as 85.4 because the unrounded score is 85.4496.}
\label{tab:rerun}
\end{table}

\subsection{Combination with a public model}
The average of Racine-Lidar-F and the public Point Transformer V3 reaches an mIoU of 85.45 and an overall accuracy of 97.14\%. It is 0.8 points of mIoU above Racine-Lidar-F alone, with an interval of 0.4 to 1.2, and 1.4 points above the public model alone, with an interval of 0.5 to 2.3. Both intervals exclude zero.

\begin{figure}[t]
\centering
\includegraphics[width=\linewidth]{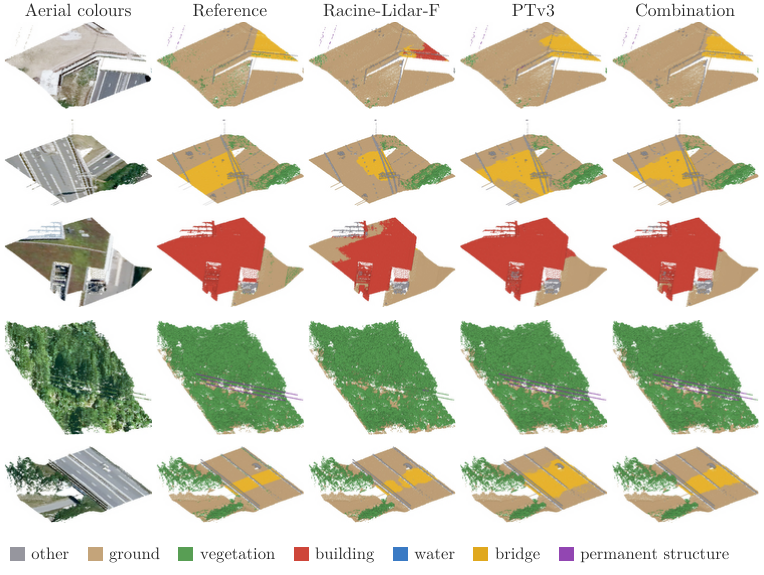}
\caption{Racine-Lidar-F, the public Point Transformer V3 and their average on five patches of the test split. They were chosen on the result, so they illustrate the changes and do not measure them. The first four are among those where the average corrects the most points of a class, for bridges (rows 1 and 2), buildings (row 3) and permanent structures (row 4). The last row is the patch where it loses the most on bridges, because the public model extends the deck too far. From top to bottom, the share of right points of our model and of the average is 88.7\% and 95.8\%, 80.5\% and 87.1\%, 81.5\% and 96.7\%, 98.0\% and 98.5\%, 95.6\% and 93.2\%.}
\label{fig:merge}
\end{figure}

No class scores lower than with Racine-Lidar-F alone. The gain is largest on permanent structures, from 77.0 to 79.9, and on bridges, from 78.5 to 80.0. Bridges stay below the public model, at 80.0 against 81.4. Figure~\ref{fig:merge} shows five places where the average changes many labels. The two models read different inputs. Ours also receive the colours, the near infrared and the returns, on voxels of 8 and 10~cm, and the public one receives the positions and the intensity on a grid of 20~cm. The gain shows that part of their errors differ. The validation split gives the public model a share of 0.3. The code and the weights of the public model are under the MIT licence, so the combination can be rebuilt from public weights and ours.

\subsection{Effect of the class constants}

\begin{figure}[t]
\centering
\includegraphics[width=\linewidth]{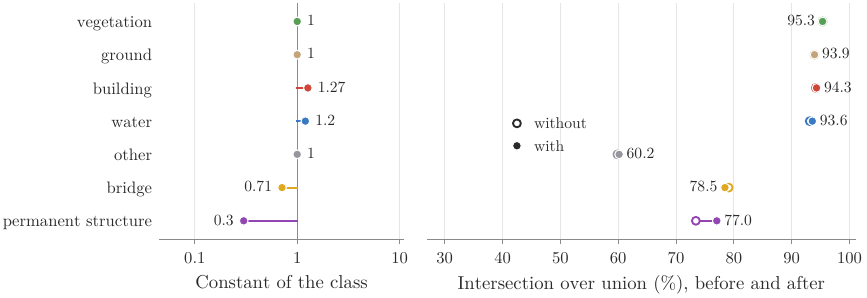}
\caption{The seven constants of the ensemble (left) and the score of each class on the test split without and with them (right).}
\label{fig:multipliers}
\end{figure}

The constants raise the mIoU of the ensemble from 84.13 to 84.68 and move its overall accuracy from 97.10\% to 97.11\% (Figure~\ref{fig:multipliers}). The score of permanent structures goes from 73.4 to 77.0. The same procedure takes the mIoU of the RandLA-Net from 77.33 to 77.51, and that of the public Point Transformer V3 from 84.12 to 84.04.

\begin{table}[t]
\centering
\footnotesize
\setlength{\tabcolsep}{4pt}
\begin{tabular}{lrrlrlrr}
\toprule
 & points & \multicolumn{2}{c}{intrusion} & \multicolumn{2}{c}{omission} & \multicolumn{2}{c}{IoU} \\
\cmidrule(lr){3-4}\cmidrule(lr){5-6}\cmidrule(lr){7-8}
 & (\%) & all & largest source & all & largest destination & without & with \\
\midrule
Other & 0.67 & 24.5 & vegetation (15.9) & 25.2 & ground (9.6) & 59.9 & 60.2 \\
Ground & 40.50 & 4.7 & vegetation (4.3) & 1.5 & vegetation (1.3) & 93.9 & 93.9 \\
Vegetation & 54.11 & 1.2 & ground (1.0) & 3.6 & ground (3.3) & 95.3 & 95.3 \\
Building & 3.34 & 2.5 & other (1.1) & 3.3 & ground (1.4) & 94.2 & 94.3 \\
Water & 1.20 & 3.0 & ground (2.7) & 3.7 & ground (3.6) & 93.1 & 93.6 \\
Bridge & 0.16 & 15.9 & ground (7.5) & 7.8 & ground (6.6) & 79.1 & 78.5 \\
Permanent structure & 0.03 & 13.2 & other (9.5) & 12.8 & other (6.3) & 73.4 & 77.0 \\
 
\bottomrule
\end{tabular}
\caption{Scene errors of Racine-Lidar-F on the official test split, in percent. The first column is the share of the 966 million reference points. Intrusion is the share of the points given to a class that belong elsewhere, and omission is the share of the points of a class that are given elsewhere (Definition~\ref{def:scene}). Parentheses give the part due to the largest confusion. The two right columns give the intersection over union without and with the class constants.}
\label{tab:scene}
\end{table}

\subsection{Errors that reach the scene}

\begin{figure}[t]
\begin{minipage}[t]{.5\linewidth}\centering\vspace{0pt}
\includegraphics[width=\linewidth]{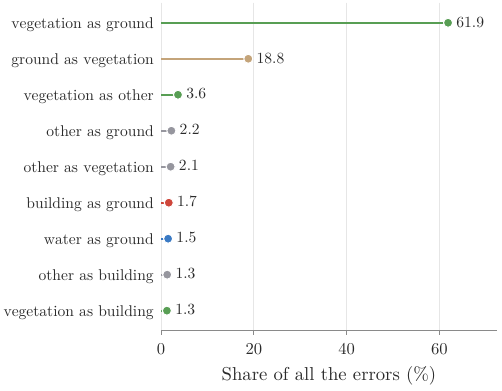}
\caption{The nine most frequent confusions, as a share of all the errors on the test split. The colour is that of the reference class.}
\label{fig:exchanges}
\end{minipage}\hfill
\begin{minipage}[t]{.47\linewidth}\centering\vspace{0pt}
\includegraphics[width=\linewidth]{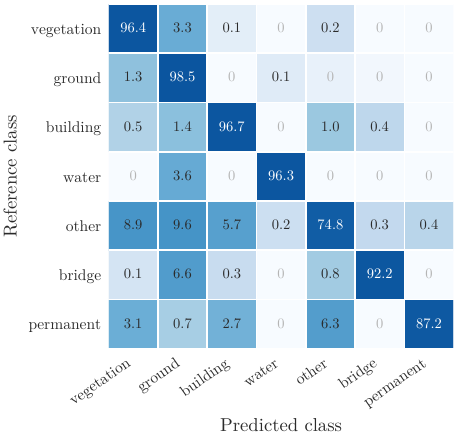}
\caption{Confusion matrix on the 966 million labelled points of the test split. Each row is a reference class and adds up to 100\%.}
\label{fig:confusion}
\end{minipage}
\end{figure}

The model mislabels 2.89\% of the points, and 81\% of these errors are exchanges between ground and vegetation (Figure~\ref{fig:exchanges}). Figure~\ref{fig:confusion} gives the full confusion matrix, and Figure~\ref{fig:examples} shows where the errors fall on five patches. Of the points labelled ground, 95.3\% are ground and 4.3\% are vegetation. A terrain surface built from them is therefore exposed to low plants. It is almost free of roofs, water and bridges, which together make 0.24\% of the points labelled ground.

\begin{figure}[t]
\centering
\includegraphics[width=.9\linewidth]{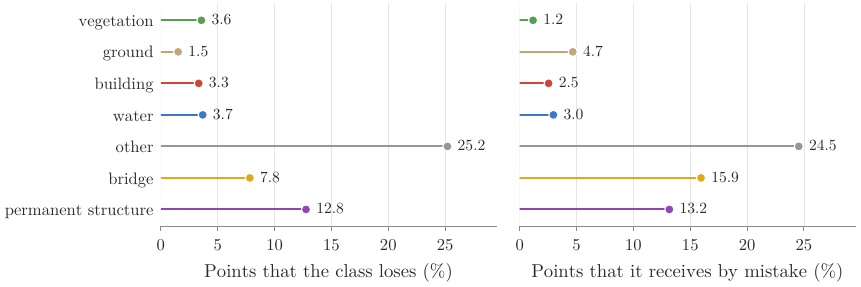}
\caption{Scene errors per class (Definition~\ref{def:scene}), omission on the left and intrusion on the right.}
\label{fig:scene}
\end{figure}

Figure~\ref{fig:scene} gives both scene errors for every class. Buildings lose 3.3\% of their points, and 2.5\% of the points they are given come from other classes. Water loses 3.7\% of its points, 99\% of them to the ground. Bridges keep 92.2\% of their points, and 15.9\% of what they are given comes from elsewhere. A twin builder should therefore check the extent of a deck before it places one. Permanent structures keep 87\% of their points, and 87\% of the points given to the class are right.

\subsection{Surfaces built from the labels}

\begin{figure}[t]
\centering
\includegraphics[width=\linewidth]{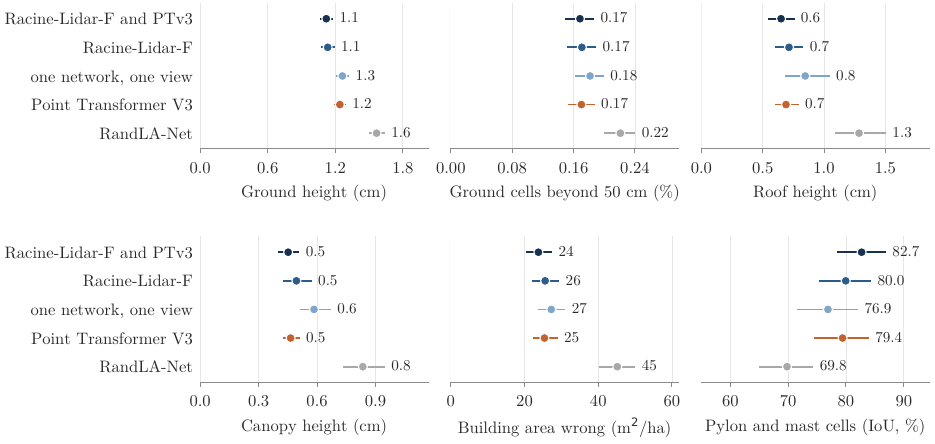}
\caption{Six of the twin errors of Table~\ref{tab:twin}. The lines are 95\% intervals over patches. The last panel is a footprint score, where higher is better.}
\label{fig:twins}
\end{figure}

On average, over the cells where both labellings contain the class, the surfaces of the twin stay within about one centimetre of those built from the reference labels (Table~\ref{tab:twin}, Figure~\ref{fig:twins}). With Racine-Lidar-F, the ground is 1.1~cm away from its reference on average, and 0.17\% of its cells are wrong by more than 50~cm. The roofs are 0.7~cm away and the canopy 0.5~cm. The building footprint coincides at 94.9\%, and the area of building missed or added is 26~m$^2$ per hectare, where the reference holds 492~m$^2$. It is 45~m$^2$ for the RandLA-Net. The footprint score of permanent structures is 80.0, against 77.0 point by point, because a cell is kept as soon as three of its points are found.

\begin{figure}[t]
\centering
\includegraphics[width=\linewidth]{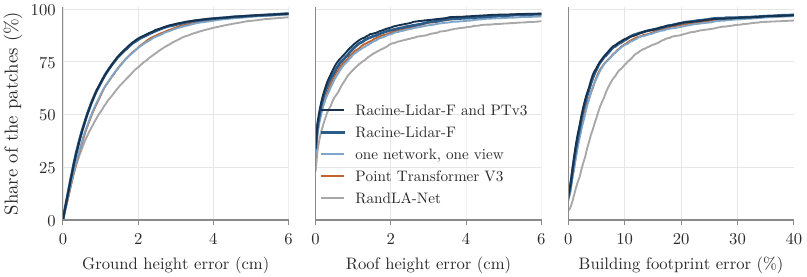}
\caption{Spread of the twin errors over the test patches. Each curve gives the share of the patches whose error is under the value on the horizontal axis. The two right panels keep the patches with at least 20~m$^2$ of building, which are 2,599 for the footprint and 2,582 for the roofs, where building must also be found under both labellings.}
\label{fig:patches}
\end{figure}

These averages hold for most places. The ground error is under 2~cm on 86\% of the patches that contain ground (Figure~\ref{fig:patches}). The curves of Racine-Lidar-F stay above those of the RandLA-Net over the whole range, for the ground, the roofs and the building footprint.

\begin{table}[t]
\centering
\footnotesize
\setlength{\tabcolsep}{1.8pt}
\begin{tabular}{lcccc}
\toprule
 & RandLA-Net & PTv3 & Racine-Lidar-F & with PTv3 \\
\midrule
Ground height error (cm) & 1.6 [1.5, 1.6] & 1.2 [1.2, 1.3] & \textbf{1.1} [1.1, 1.2] & \textbf{1.1} [1.1, 1.2] \\
Ground cells wrong by more than 50 cm (\%) & 0.22 [0.20, 0.24] & \textbf{0.17} [0.15, 0.19] & \textbf{0.17} [0.15, 0.19] & \textbf{0.17} [0.15, 0.19] \\
Ground cells lost (\%) & 1.36 [1.31, 1.42] & 1.19 [1.12, 1.27] & \textbf{0.92} [0.88, 0.97] & 1.04 [0.99, 1.10] \\
Roof height error (cm) & 1.3 [1.1, 1.5] & 0.7 [0.6, 0.8] & 0.7 [0.6, 0.8] & \textbf{0.6} [0.6, 0.8] \\
Roof cells wrong by more than 1 m (\%) & 0.41 [0.35, 0.48] & 0.21 [0.18, 0.24] & 0.20 [0.17, 0.24] & \textbf{0.19} [0.16, 0.23] \\
Canopy height error (cm) & 0.8 [0.7, 0.9] & \textbf{0.5} [0.4, 0.5] & \textbf{0.5} [0.4, 0.6] & \textbf{0.5} [0.4, 0.5] \\
Building footprint (IoU, \%) & 91.2 [90.4, 92.0] & 95.0 [94.4, 95.5] & 94.9 [94.3, 95.5] & \textbf{95.3} [94.6, 95.8] \\
Building area wrong (m$^2$ per hectare) & 45.2 [40.5, 49.8] & 25.4 [22.5, 28.7] & 25.6 [22.3, 29.2] & \textbf{23.8} [20.7, 27.3] \\
Canopy footprint (IoU, \%) & 92.0 [91.8, 92.3] & 92.6 [92.4, 92.9] & \textbf{93.4} [93.1, 93.6] & \textbf{93.4} [93.2, 93.6] \\
Water footprint (IoU, \%) & 92.2 [90.8, 93.4] & 92.2 [90.4, 93.6] & 94.5 [93.5, 95.3] & \textbf{94.6} [93.6, 95.4] \\
Bridge footprint (IoU, \%) & 62.9 [57.9, 67.9] & \textbf{80.8} [77.7, 83.4] & 79.6 [74.3, 84.3] & 80.7 [75.6, 85.1] \\
Permanent structure footprint (IoU, \%) & 69.8 [65.1, 74.2] & 79.4 [74.7, 83.8] & 80.0 [75.5, 84.2] & \textbf{82.7} [78.5, 86.8] \\
 
\bottomrule
\end{tabular}
\caption{Twin errors on the test split (Definition~\ref{def:twin}), with the class constants fitted on the validation split for each model. Brackets give the 95\% interval over patches. A ground cell is lost when it contains ground under the reference labels and not under the predicted ones. Lower is better for heights, lost cells and wrong areas, and higher is better for footprints. Bold marks the best value of a row.}
\label{tab:twin}
\end{table}

\section{Threats to validity}\label{sec:threats}

Table~\ref{tab:published} compares results obtained with different inputs, budgets and final corrections. We found no correction of class priors described for the other rows, and such a correction could also raise their scores. Table~\ref{tab:rerun} removes this difference for the RandLA-Net of the mapping agency and for one Point Transformer V3. The other rows are quoted from their authors and we did not run them.

The class constants depend on the program that computes the probabilities. The public release of the first training came with its own constants, and its evaluation gave an mIoU of 82.10 and an overall accuracy of 96.91\%. That evaluation used the inputs of the first training, which the simpler inputs of Section~\ref{sec:inputs} replace. With the simpler inputs, the same networks with the same constants give an mIoU of 79.46 and an overall accuracy of 96.77\%, and constants fitted by the procedure of Section~\ref{sec:protocol} give 84.10. A user who changes the input chain should fit the seven constants again.

FRACTAL covers five regions in the south of France, with one density class and one national programme of flights. Terrain, roofs and sensors differ elsewhere. The scores say nothing about a survey at five points per square metre, and a new area calls for a check on labelled patches before its scenes are used.

The reference labels were corrected by hand and still contain errors, mostly at the borders of classes, and the colours come from images taken on other dates \citep{gaydon2024fractal}. They bound the scores that any model can reach, and they affect every row of Table~\ref{tab:published}.

Each training was run with one seed. The bootstrap measures the variation of the score over places and leaves out its variation over training seeds. The score of permanent structures rests on few places, which explains the width of the intervals of the mIoU.

The scene and twin errors compare two labellings of the same points on patches of 50~m. They do not measure a finished scene, and they do not measure the performance of a model trained in it.

\section{Reproducibility}\label{sec:repro}

The weights of the second training, which give the scores of this paper, are public on the model page \citep{racine2026lidarf} under a research licence, with the inference program, the class mapping, the class constants and the evaluation. They replace the first release, which scored 82.10. FRACTAL and the RandLA-Net weights are public under the open licence of the French state, and the Point Transformer V3 weights are public under the MIT licence. Tables~\ref{tab:rerun}, \ref{tab:scene} and~\ref{tab:twin} are recomputed from one confusion matrix and one vector of twin sums per patch and per model, so every value and every interval can be replayed offline without a graphics card. A fresh evaluation of every model on both splits runs on one graphics card. The training and evaluation code, the constants of the other models and the files per patch are available from the authors on request.

\section{Conclusion}

Racine-Lidar-F turns a national LiDAR survey into labelled points that a twin builder can read directly. Its mIoU of 84.68 and its overall accuracy of 97.11\% are above every value we found published by other authors on the FRACTAL test split. Under one protocol, it is 7.2 points of mIoU above the public baseline of the mapping agency, and its average with a public Point Transformer V3 reaches 85.45. The surfaces built from its labels stay within about one centimetre of the reference for the ground, the roofs and the canopy.

\section*{Acknowledgements}
We acknowledge the EuroHPC Joint Undertaking for awarding this project access to the Leonardo supercomputer, hosted by CINECA in Italy, under the allocation EHPC-AIF-2026FL01-1484. We thank the Institut national de l'information g\'eographique et foresti\`ere for the FRACTAL dataset, the Lidar HD survey and the public baseline. Generative AI tools were used to help write this article. The authors checked its content and take responsibility for it.

\FloatBarrier

\bibliographystyle{plainnat}
\bibliography{refs}

\end{document}